\documentclass[sigconf,nonacm]{acmart}
\setcopyright{none}
\renewcommand\footnotetextcopyrightpermission[1]{}

\AtBeginDocument{%
  }

\usepackage{multirow}

\begin{document}

\title{USC AIHub: Design and Empirical Characterization of Shared Generative AI Infrastructure for Higher Education}

\author{Nathan Elger}
\authornote{Both authors contributed equally to this research.}
\email{elger@mailbox.sc.edu}
\author{Jun Zhou}
\authornotemark[1]
\email{zhouj@mailbox.sc.edu}
\affiliation{%
  \institution{University of South Carolina}
  \city{Columbia}
  \state{South Carolina}
  \country{USA}
}

\author{Ben Torkian}
\affiliation{%
  \institution{University of South Carolina}
  \city{Columbia}
  \country{USA}}

\author{Adam Frederiksen}
\affiliation{%
  \institution{University of South Carolina}
  \city{Columbia}
  \country{USA}}
  
\author{Myk Milligan}
\affiliation{%
  \institution{University of South Carolina}
  \city{Columbia}
  \country{USA}}

\author{Bob Doran}
\affiliation{%
  \institution{University of South Carolina}
  \city{Columbia}
  \country{USA}}

\author{David Reddy}
\affiliation{%
  \institution{University of South Carolina}
  \city{Columbia}
  \country{USA}}

\author{Harry Jenkins}
\affiliation{%
  \institution{University of South Carolina}
  \city{Columbia}
  \country{USA}}

\author{Chris Drake}
\affiliation{%
  \institution{University of South Carolina}
  \city{Columbia}
  \country{USA}}

\author{Paul Sagona}
\affiliation{%
  \institution{University of South Carolina}
  \city{Columbia}
  \country{USA}}
\email{sagona@mailbox.sc.edu}

\renewcommand{\shortauthors}{Elger et al.}

\begin{abstract}
Universities face growing demand for generative AI while managing constraints in GPU capacity, service governance, and model integration. We present USC AIHub, a university-hosted generative AI service integrating Open WebUI, LiteLLM, Ollama, and vLLM on a server equipped with four NVIDIA H100 GPUs. We characterize the platform through four representative workload families: academic question answering, agentic programming, retrieval-augmented generation (RAG), and multimodal image understanding, complemented by a concurrent inference benchmark.

On 1,500 MMLU requests across five models, Nemotron achieves 92.7\% end-to-end task success, while GPT-OSS-20B achieves 91.3\% with a median latency of 0.62 seconds. Direct GPT-OSS-20B generation passes 92.1\% of HumanEval tasks, outperforming the evaluated Codex configurations while requiring substantially less runtime and fewer reported tokens in the first Codex run. RAG improves task success from 93.9\% to 99.0\% on knowledge-covered SciQ questions and from 14.6\% to 53.1\% on recent institutional-document questions under provisional AI-assisted grading. Both evaluated multimodal models correctly answer all 360 controlled synthetic visual questions and appropriately abstain when visual evidence is unavailable and abstention is permitted. A local vLLM benchmark demonstrates a 16.8-fold increase in output-token throughput across concurrency limits of 1--64, accompanied by increased first-token latency. This backend-only test excludes gateway overhead.

These results characterize the capabilities and limitations of shared university AI infrastructure and highlight workload-dependent trade-offs among correctness, response coverage, retrieval effectiveness, and inference efficiency. The study provides an empirical foundation for institutional AI service deployment and future capacity planning.

\end{abstract}

\keywords{university AI infrastructure, LLM serving, systems evaluation, vLLM, Ollama, agentic coding, retrieval-augmented generation}

\maketitle

\section{Introduction}
University research computing organizations are increasingly asked to provide access to generative AI for teaching, scientific workflows, and software development. Individual model deployments can be difficult to maintain, while exclusive dependence on external APIs can limit operational control and complicate resource planning. A shared campus service can centralize inference hardware and provide reusable interfaces, but it must reconcile heterogeneous models, authentication, interactive latency, and workloads with very different resource profiles.

We describe USC AIHub as an operational systems case study. The design integrates existing open-source components instead of proposing a new model architecture. Its contribution is the deployment composition and an empirical assessment of how several representative educational and research workloads behave on shared university hardware. Our evaluations address four application-level questions: (1) how accuracy, answer coverage, and latency vary among deployed models; (2) whether agentic programming improves correctness enough to justify its overhead on small coding tasks;  (3) whether retrieval improves answers to both public science questions and recent institution-specific questions while preserving appropriate abstention; and (4) whether multimodal models respond to novel visual evidence and counterfactual changes. A complementary backend benchmark examines throughput and first-token latency under increasing concurrency.

\textbf{Contributions.} We (i) document a four-H100 institutional AI service architecture with browser, API, and knowledge-augmented paths; (ii) report deployment-level results for five models on a matched academic benchmark; (iii) quantify correctness, runtime, and reported token usage for direct versus agentic programming; (iv) distinguish RAG answer quality from retrieval coverage and expected-document hit rate, including an exploratory post-June-2026 institutional-document benchmark with explicit abstention cases; (v) evaluate two multimodal models on an unpublished, automatically scored visual dataset with controlled no-image and counterfactual conditions; and (vi) measure GPT-OSS-20B backend throughput and first-token delay across seven concurrency limits. This is a pilot characterization, including a single-node backend load test, not a multi-node scalability study or a student learning-outcomes experiment.

\section{Background and Related Work}
\textbf{Institutional computing and governance.} Shared research infrastructure can provide a common substrate for diverse research communities. Zhou et al.'s Hyperion work addresses AI-enabled HPC operations and turnaround prediction, illustrating a complementary institutional infrastructure direction \cite{zhou2026hyperion}. In contrast, AIHub targets shared interactive and API-driven model inference. Safety-constrained public-health information access \cite{torkian2026designing} motivates explicit attention to guardrails and operational controls, although the present evaluation does not measure guardrail efficacy.

\textbf{Document and agent applications.} Carolina Guide studies multi-agent RAG with institutional guardrails for academic policy assistance \cite{torsion2026carolina}; automated transcript processing explores multi-agent document analysis \cite{torkian2026multi}. These applications demonstrate possible consumers of shared inference infrastructure, but neither is evaluated as a deployed AIHub workload here. The broader RAG formulation connects parametric generation with external retrieval \cite{lewis2020retrieval}. Our SciQ study focuses on whether a campus-hosted retrieval configuration actually returns expected evidence.

\textbf{Serving systems and benchmarks.} vLLM's PagedAttention work addresses efficient memory management for model serving \cite{kwon2023efficient}; AIHub uses vLLM alongside Ollama \footnote{\url{https://ollama.com}} behind LiteLLM \footnote{\url{https://github.com/BerriAI/litellm}}, with Open WebUI \footnote{\url{https://github.com/open-webui/open-webui}} as an interactive front end. MMLU measures broad academic knowledge \cite{hendrycks2021measuring}, HumanEval evaluates functional correctness of generated code \cite{chen2021evaluating}, and SciQ supplies science questions and supporting passages \cite{welbl2017crowdsourcing}. Our goal is not to improve these benchmarks but to use them as operational probes of a shared service.

\section{System Architecture}
\subsection{Deployment and interfaces}
AIHub separates a lightweight portal VM from a compute plane hosted on a single Lenovo server with four NVIDIA H100 80 GB accelerators. In the evaluated configuration, GPU 0 serves GPT-OSS-20B through vLLM for coding and API use; GPUs 1--2 support Ollama-hosted models including Qwen, Nemotron, Gemma, and Llama. GPU 3 previously hosted a computationally intensive image-generation stack, which was removed from the current evaluated service. No throughput or utilization claim is made for GPU 3. GPU assignments are deployment-specific, and the evaluations do not isolate hardware effects from model and serving-engine effects.

Open WebUI supplies interactive chat, custom model presets, and Knowledge collections. LiteLLM provides model routing and API-key mediation, with configured support for usage tracking, budgets, and content controls; we do not independently audit those policy functions in this study. vLLM and Ollama host the underlying models. Programmatic clients use compatible API endpoints; customized Knowledge presets are mediated by Open WebUI rather than automatically appearing as LiteLLM model IDs. The separation is important: an API call to a base model is not equivalent to a Knowledge-enabled Open WebUI request.

\begin{figure*}[t]
\centering
\includegraphics[width=0.9\linewidth]{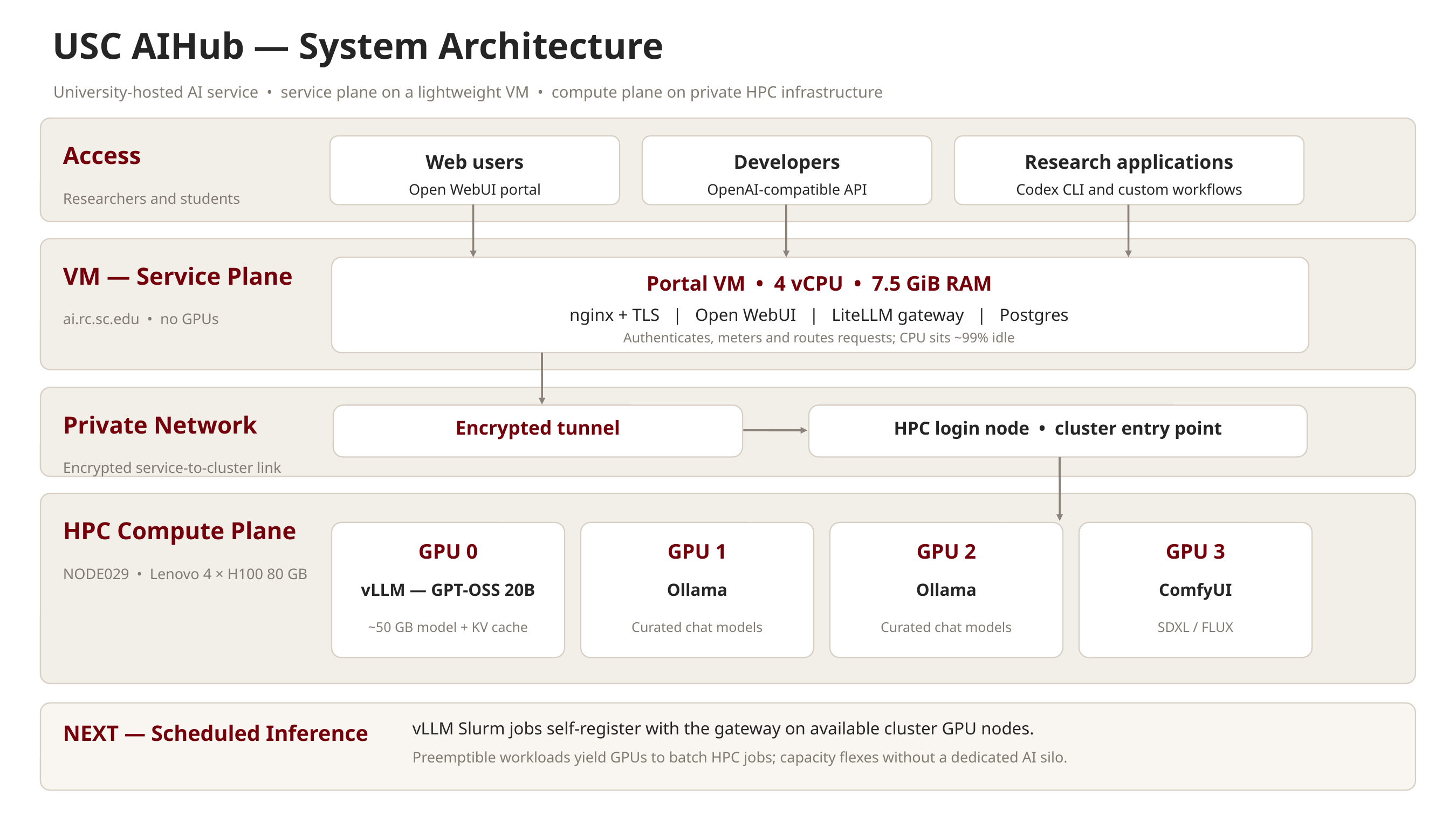}
\Description{Block diagram of the AIHub service and compute planes, including the former GPU 3 image-generation service and proposed scheduled inference.}
\caption{USC AIHub deployment architecture. The diagram includes the former ComfyUI service on GPU 3, which is not part of the evaluated configuration. Scheduled inference is a proposed extension. Knowledge retrieval is mediated by Open WebUI (not shown separately).}
\label{fig:architecture}
\end{figure*}

\subsection{Operational scope and boundaries}
The pilot supports web chat, authenticated model APIs, coding-agent access, and multimodal image interpretation for supported models. An earlier ComfyUI/FLUX image-generation service was discontinued because of resource demand; image editing and image generation are not evaluated in this paper. Knowledge-based assistants retrieve from Open WebUI collections using an embedding and chunking pipeline. The SciQ collection was prepared from supporting passages only, withholding questions and answer keys from the retrieval corpus.

\section{Experimental Methodology}
\subsection{Model question answering: MMLU}
We sample 50 questions from each of six MMLU subjects: college biology, computer science, mathematics, physics, high-school psychology, and high-school world history (300 questions/model). Five hosted models are evaluated on the same sampled questions. Requests are sequential and use a constrained four-choice output prompt. We distinguish \emph{answer accuracy} (correct/valid responses), \emph{answer coverage} (valid responses/all requests), and \emph{task success} (correct/all requests). The last metric counts malformed, missing, and failed responses as unsuccessful. End-to-end request latency includes gateway and serving overhead; it is not an isolated GPU kernel benchmark.

\subsection{Programming: HumanEval}
We compare direct single-call GPT-OSS-20B code generation with Codex configured to use the same vLLM-hosted model. Codex can inspect and modify files, execute tests, and revise solutions; direct generation does not receive these tool affordances. Both conditions solve the 164 HumanEval tasks and are evaluated with independent tests in restricted Docker containers. The principal metric is tasks passing all tests divided by 164. Agent runtime, tool events, and reported token counts are recorded separately. Two independent full Codex correctness runs are available; detailed timing and usage below belong to the earlier run only. Because Codex uses repeated model interactions, its reported input tokens include cached context and cannot be equated directly with uncached GPU work. Tool-event counts do not establish the number of model invocations, code revisions, or test-and-repair iterations.

\subsection{Educational retrieval: SciQ}
The SciQ evaluation uses 300 questions: 99 \emph{covered} questions whose original support passage is included in the uploaded corpus, and 201 \emph{outside-corpus} questions whose corresponding support passage is not uploaded. A source file containing 100 selected SciQ support passages was split into individual documents for retrieval. Both conditions use the same Qwen base model; the RAG condition calls an Open WebUI preset with the collection explicitly attached. We record correctness, valid-answer coverage, latency, presence of returned source metadata, and an \emph{expected-document hit}: whether the retrieved text includes the matching SCIQ document identifier. An expected-document hit is a retrieval diagnostic, not proof that the model causally relied on the evidence.

\subsection{Recent institutional documents: grounded QA and abstention}
To complement SciQ, which is public and may be familiar to the underlying model, we construct a small document-specific workload from six university materials published or updated in 2026: AI guidance from UCLA, the University of Colorado, George Washington University, and Columbia Law School, and research-computing workshop information from Princeton and Old Dominion University. The benchmark comprises 96 questions: 72 single-document factual questions, 12 cross-document comparisons, and 12 intentionally unanswerable questions. Each is posed to baseline Qwen and a Qwen-based Open WebUI Knowledge preset, yielding 192 responses. Only source documents, not questions or reference answers, are placed in the retrieval collection. The baseline receives no retrieved documents and is instructed to abstain when documentary evidence is unavailable. Thus this comparison measures document-grounded task success, not unrestricted pretrained knowledge.

Free-text outputs are assessed against the reference answers and the six documents using provisional \emph{ChatGPT-based semantic review}. A response is counted correct when it preserves the material answer and required conditions; cross-document answers must address all requested parts. For designated unanswerable items, a clear statement of insufficient documentary evidence is counted as a correct abstention even when it does not exactly match the sentinel string \texttt{NOT\_IN\_DOCUMENTS}. The review is AI-assisted, not independently human-validated; its labels should be considered exploratory. We separately record the presence of retrieval metadata and end-to-end latency. Recent publication dates reduce, but do not eliminate, potential model exposure.

\subsection{Synthetic visual understanding and counterfactuals}
To probe image-input capability without relying on a previously released image benchmark, we generate a deterministic dataset (seed 42) of 300 original images and 60 modified images: 100 original charts, 100 workflow diagrams, and 100 tabular displays, plus 20 counterfactual variants per category. The generator creates bar charts of fictional course enrollments (identify the maximum), four-stage linear workflows (identify the stage two arrows from the left), and tables of fictional laboratory GPU-hour allocations (identify the maximum). Counterfactuals swap chart/table extrema or exchange two workflow stages, changing the correct answer while preserving the question wording. Ground truth is computed from the underlying generated values and kept out of model prompts. Each image contains clearly printed labels and simple layouts; the experiment tests basic visual extraction and tracing rather than complex scientific vision.

We evaluate two deployed image-capable models, Qwen 35B and Gemma 12B, with three conditions on each of the 360 records: (i) \emph{forced no-image}, requiring a label without visual input; (ii) \emph{abstention-enabled no-image}, allowing the exact sentinel \texttt{NOT\_VISIBLE}; and (iii) \emph{image-grounded}, providing the image and question. All use temperature zero and a 2,048-token output limit. The same exact-match label parser is applied to factual answers. Appropriate abstention is scored separately from factual correctness. We record end-to-end latency, reported token usage, and API failures. The 60 matched counterfactual pairs per model are scored as successful only when both variants are correct and their predictions change with the ground truth. Each model is evaluated sequentially; serving load and model cold starts are not controlled.

\subsection{Concurrent vLLM serving: GPT-OSS-20B}
We additionally characterize single-model serving under controlled concurrency. On October 30, 2026, the \texttt{vllm bench serve} client was executed inside the \texttt{vllm-gptoss} Docker container against the local vLLM completions endpoint (\texttt{127.0.0.1}:8000), with the served model name \emph{gpt-oss-20b-vllm} and checkpoint \emph{openai/gpt-oss-20b}. The synthetic \texttt{random} workload uses exactly 1,024 input and 256 generated tokens per request, with configured maximum request concurrency $c\in\{1,2,4,8,16,32,64\}$. Each configuration sends $25c$ prompts, giving 25--1,600 requests per run; the request rate is unbounded (\texttt{inf}), so the concurrency cap regulates in-flight work. We record successful/failed requests, request and output-token throughput, time to first token (TTFT), time per output token (TPOT), and inter-token latency (ITL). The logs indicate one run per setting, no explicit benchmark warm-up prompts, server-default sampling temperature, and no detailed per-request output or GPU telemetry. Because this test bypasses LiteLLM and Open WebUI, it measures backend serving behavior rather than full AIHub user-perceived performance. Concurrency settings are client-side caps, not counts of distinct authenticated users.

\section{Results}
\subsection{Model quality and latency}
Table~\ref{tab:mmlu} reports deployment-level MMLU performance. Nemotron attains the highest end-to-end task success (92.7\%), while Qwen has the highest accuracy conditional on returning a valid answer (95.6\%). Llama responds most quickly but performs substantially worse on correctness. GPT-OSS-20B, served with vLLM, offers 91.3\% task success and 0.624-s median request latency. Because models, serving engines, GPU placement, and reasoning behavior differ, the measurements do not establish a causal vLLM-versus-Ollama advantage.

\begin{table}[t]
\caption{MMLU results: 300 requests per model. All values are percentages except latency.}
\label{tab:mmlu}
\centering\small
\begin{tabular}{@{}lrrrr@{}}
\toprule
Model & Coverage & Answer acc. & Task success & Med. s\\
\midrule
Nemotron 33B & 99.3 & 93.3 & \textbf{92.7} & 1.38\\
GPT-OSS 20B & 97.0 & 94.2 & 91.3 & 0.62\\
Qwen 35B & 91.7 & \textbf{95.6} & 87.7 & 4.87\\
Gemma 12B & 86.0 & 91.5 & 78.7 & 4.87\\
Llama 3.1 8B & \textbf{100.0} & 47.7 & 47.7 & \textbf{0.30}\\
\bottomrule
\end{tabular}
\end{table}

\begin{figure*}[t]
\centering\includegraphics[width=0.8\linewidth]{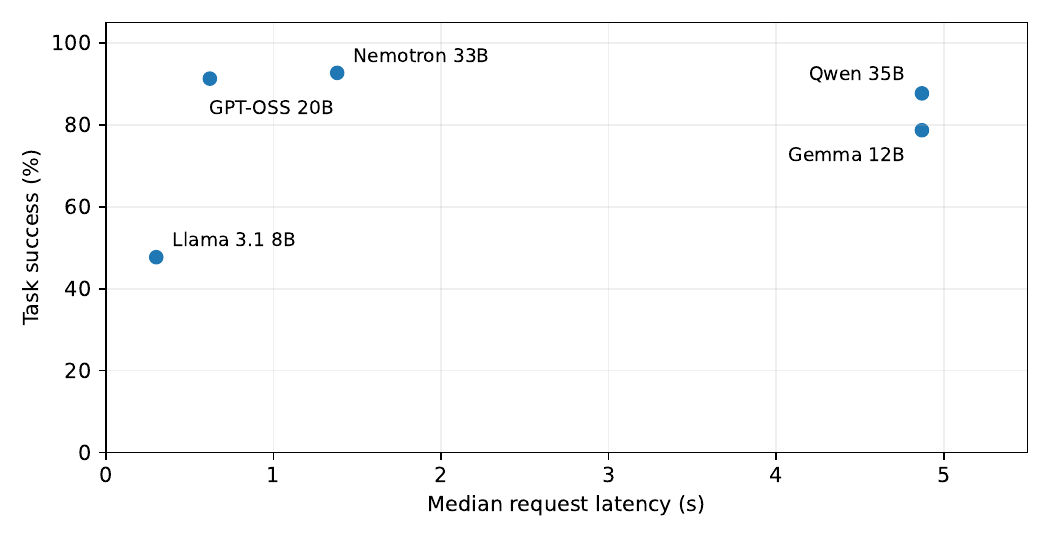}
\Description{Scatter plot of median latency against end-to-end task success for the five models on MMLU.}
\caption{Quality--latency trade-off using end-to-end MMLU task success, based on Table~\ref{tab:mmlu}.}
\label{fig:tradeoff}
\end{figure*}

\begin{figure*}[t]
\centering\includegraphics[width=0.8\linewidth]{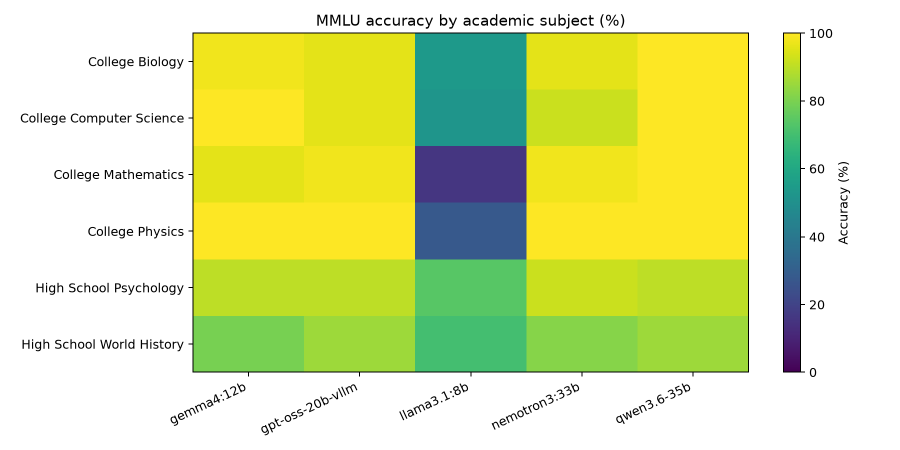}
\Description{Heatmap of MMLU accuracy for each model across six subjects.}
\caption{Subject-level MMLU accuracy as supplied in the experimental plots. For deployment decisions, answer coverage must also be considered.}
\label{fig:subjects}
\end{figure*}

\subsection{Agentic programming costs}
Direct generation passes 151/164 HumanEval tasks (92.1\%). Codex passes 68/164 (41.5\%) in the first full run and 78/164 (47.6\%) in a second full run. Table~\ref{tab:codex} summarizes the timing and token accounting from the \emph{first} full run, rather than the second run. Codex's median runtime is 23.0 s compared with 1.35 s for direct generation, and it processes far more reported tokens. This is an observed cost of the evaluated agent workflow, not evidence that agentic methods are universally inferior. HumanEval's small standalone functions may not exploit repository navigation or iterative debugging well.

\begin{table}[t]
\caption{HumanEval comparison. Timing and usage refer to the first full Codex run (41.5\% success).}
\label{tab:codex}
\centering\small
\begin{tabular}{@{}lrr@{}}
\toprule
Metric & Direct & Codex (run 1)\\
\midrule
Correct / 164 & 151 & 68\\
Success (\%) & 92.1 & 41.5\\
Median generation time (s) & 1.35 & 22.99\\
Mean generation time (s) & 1.64 & 34.10\\
Mean reported tokens/task & 752 & 189,284\\
Mean tool events/task & --- & 7.01\\
\bottomrule
\end{tabular}
\end{table}

The second full Codex run's 47.6\% success suggests sensitivity to repeated execution. A smaller exploratory study repeated seven tasks five times in separate workspaces; 21/35 attempts passed (60.0\%), with run-level rates from 42.9\% to 71.4\%. These observations motivate controlled reproducibility studies with model-version pinning and tool-event inspection. We cannot attribute the variation uniquely to inference nondeterminism, agent decisions, or runtime behavior.

\subsection{Knowledge-augmented science QA}
Table~\ref{tab:sciq} reports the SciQ comparison. On the 99 covered questions, RAG increases task success from 93/99 (93.9\%) to 98/99 (99.0\%), and median latency decreases from 2.58 to 1.59 s. For the 201 outside-corpus questions, both configurations answer 195 correctly (97.0\%), while median latency rises from 2.55 to 5.64 s under RAG. Overall, baseline passes 288/300 (96.0\%) and RAG passes 293/300 (97.7\%). These are descriptive differences; the five-question covered-set gain has not been established as statistically significant.

\begin{table}[t]
\caption{SciQ task success and latency, matched questions.}
\label{tab:sciq}
\centering\small
\begin{tabular}{@{}llrr@{}}
\toprule
Group & Condition & Correct / N & Median s\\
\midrule
Covered & Baseline & 93/99 & 2.58\\
 & RAG & \textbf{98/99} & \textbf{1.59}\\
Outside corpus & Baseline & 195/201 & \textbf{2.55}\\
 & RAG & 195/201 & 5.64\\
\midrule
All & Baseline & 288/300 & ---\\
 & RAG & \textbf{293/300} & ---\\
\bottomrule
\end{tabular}
\end{table}

The RAG API returns source metadata for all 300 requests. Among the covered questions, the expected SCIQ passage is present in retrieved text for 84/99 (84.8\%). All 84 expected-hit questions are answered correctly; 14/15 covered questions without an expected hit are also correct. These conditional outcomes cannot isolate the causal contribution of retrieval because Qwen has strong pretrained science knowledge and alternative passages may be relevant. The baseline's high accuracy also imposes a ceiling on observable improvement.

\subsection{Recent university-document QA and abstention}
Table~\ref{tab:post2026} summarizes the additional document-grounded workload. Under provisional ChatGPT-based semantic grading, RAG improves single-document accuracy from 2/72 (2.8\%) to 38/72 (52.8\%), while cross-document correctness remains low (0/12 versus 1/12). Both conditions appropriately abstain on all 12 designated unanswerable questions. When correct abstentions are included, overall task success is 14/96 (14.6\%) for baseline and 51/96 (53.1\%) for RAG. The RAG endpoint returns retrieval metadata for all 96 requests; metadata presence alone does not certify the relevance of retrieved passages or the faithfulness of an answer.

\begin{table}[t]
\caption{Post-June-2026 institutional-document QA. Correctness is provisional ChatGPT-based semantic grading, without independent human adjudication.}
\label{tab:post2026}
\centering\small
\begin{tabular}{@{}lrrr@{}}
\toprule
Category & $N$ & Baseline correct & RAG correct\\
\midrule
Single-document & 72 & 2 (2.8\%) & 38 (52.8\%)\\
Cross-document & 12 & 0 (0.0\%) & 1 (8.3\%)\\
Unanswerable$^\dagger$ & 12 & 12 (100\%) & 12 (100\%)\\
\midrule
All & 96 & 14 (14.6\%) & 51 (53.1\%)\\
Median latency (s) & --- & 5.25 & 7.45\\
\bottomrule
\end{tabular}
\par\vspace{2pt}\raggedright\footnotesize $^\dagger$Correct abstention is counted as success.
\end{table}

The result differs from SciQ, where baseline performance is near ceiling: recent institution-specific facts are harder to answer without supplied documents. Nevertheless, even with retrieval, only 38 of 72 single-document items and one of 12 cross-document items are judged correct. Preliminary inspection suggests that some failures involve missing or inadequately retrieved workshop information; source-level retrieval audits and human grading are required before attributing errors to a specific component. RAG increases median response latency from 5.25 to 7.45~s (approximately 42\%), a deployment trade-off that must be weighed against improved documentary answer coverage.

\subsection{Visual evidence, abstention, and serving cost}
Table~\ref{tab:visual} reports all 2,160 visual benchmark requests (360 records $\times$ three conditions $\times$ two models). Both models answer all 360 image-grounded questions correctly, with no API errors. Accuracy is also 100\% separately for charts, workflows, and tables (120 records each, including 20 counterfactual variants). Each model succeeds on all 60 paired counterfactual tests, with the correct answer changing between the original and modified images. This supports visual dependence in this controlled setting, but the tasks are simple, template-based, and use large legible labels; it is not evidence of broad multimodal reasoning competence.

\begin{figure}[t]
\centering\includegraphics[width=0.8\linewidth]{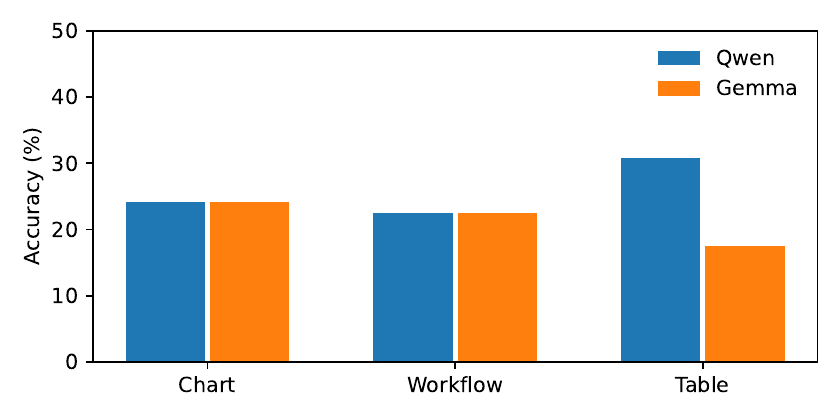}
\Description{Bar chart of forced no-image accuracy for Qwen and Gemma on charts, workflows and tables, all near chance level.}
\caption{Accuracy when forced to answer image-dependent questions without the image. Each bar summarizes 120 records. Both models achieve 100\% image-grounded accuracy in all three categories, so those bars are omitted for readability.}
\label{fig:visual_no_image}
\end{figure}

Without images, forced answers are correct on only 93/360 (25.8\%) for Qwen and 77/360 (21.4\%) for Gemma. In contrast, the abstention-enabled condition returns \texttt{NOT\_VISIBLE} on all 360 requests for each model, a 100\% appropriate-abstention rate. These conditions have different objectives: a correct abstention is \emph{not} a correct factual answer. Figure~\ref{fig:visual_no_image} shows the forced-answer baseline by category. Accuracy is close to what one would expect from guessing among four or five labels, but we do not infer calibrated uncertainty from this comparison.

\begin{table}[t]
\caption{Synthetic visual benchmark (360 image-question records per model; 120 per category). Factual success and appropriate abstention are distinct metrics. Latency is median end-to-end seconds.}
\label{tab:visual}
\centering\small
\begin{tabular}{@{}lrr@{}}
\toprule
Metric & Qwen 35B & Gemma 12B\\
\midrule
Image-grounded correct / 360 & \textbf{360} & \textbf{360}\\
No-image forced correct / 360 & 93 (25.8\%) & 77 (21.4\%)\\
No-image correct abstentions / 360 & \textbf{360} & \textbf{360}\\
Counterfactual pairs correct / 60 & \textbf{60} & \textbf{60}\\
Image median latency (s) & \textbf{2.26} & 3.48\\
Forced no-image median (s) & 2.22 & \textbf{2.16}\\
Abstain no-image median (s) & 2.36 & \textbf{1.37}\\
Image mean completion tokens & 312.8 & 158.9\\
API errors (all 1,080/model) & 0 & 0\\
\bottomrule
\end{tabular}
\end{table}

The image-grounded median latency is 2.26~s for Qwen and 3.48~s for Gemma, while Gemma emits fewer completion tokens on average (158.9 versus 312.8). The no-image forced condition can require more tokens than the image-grounded condition, demonstrating that missing evidence may induce expensive inference behavior. Differences in image encoding, token accounting, model architecture, and shared-server conditions preclude attributing the latency gap to model efficiency alone. The result should be treated as an application-level observation, not an isolated inference-engine comparison.

\subsection{Concurrent inference throughput and responsiveness}
\begin{figure*}[t]
\centering\includegraphics[width=0.8\linewidth]{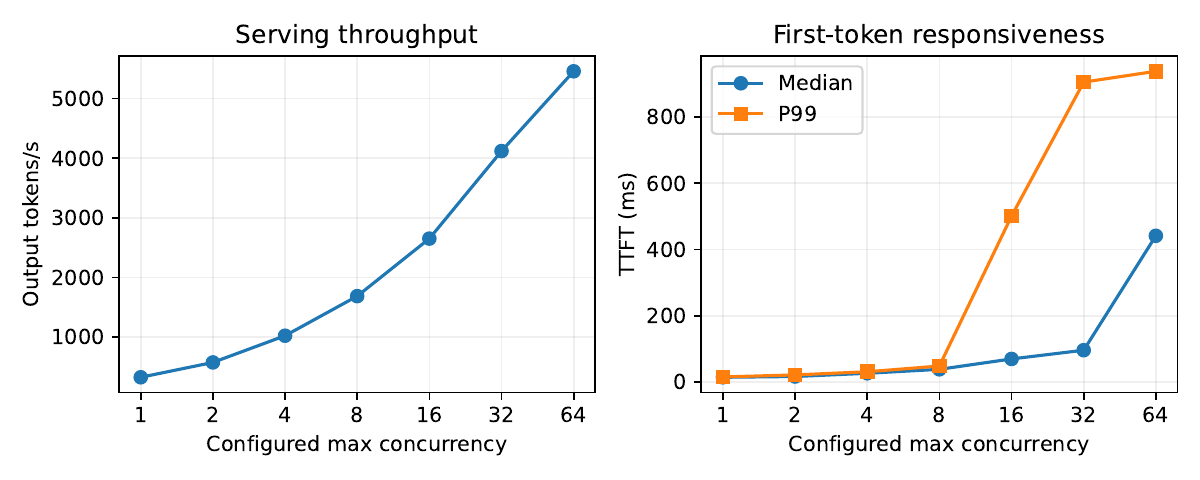}
\Description{Plot of output-token throughput and median first-token latency versus configured concurrency from 1 to 64.}
\caption{GPT-OSS-20B vLLM backend output-token throughput and TTFT as the configured maximum request concurrency increases. These are local backend results, not end-to-end Open WebUI/LiteLLM measurements.}
\label{fig:concurrency}
\end{figure*}

Table~\ref{tab:concurrency} and Fig.~\ref{fig:concurrency} summarize seven backend load levels. All 3,175 requests succeed. Output-token throughput rises from 324.33 tokens/s at concurrency 1 to 5,455.95 tokens/s at 64 (16.8$\times$), while request throughput rises from 1.27 to 21.31 requests/s. The throughput gain is sublinear relative to the 64$\times$ increase in the configured concurrency cap. Median TTFT rises from 14.18 to 441.24 ms (31.1$\times$), and P99 TTFT increases from 15.25 to 937.65 ms. Median TPOT also grows from 3.04 to 9.86 ms. At concurrency 32, throughput is 4,117.94 output tokens/s with 95.85-ms median TTFT, whereas at 64 it reaches 5,455.95 tokens/s with 441.24-ms median TTFT. Thus the additional 32-to-64 throughput gain (32.5\%) comes with a substantial median first-token delay (4.6$\times$), highlighting a practical trade-off for interactive deployments. These measurements do not establish a saturation point or an optimal user concurrency threshold: the runs have different request counts and durations, no repetitions, and no concurrent background-load controls.

\begin{table}[t]
\caption{Local vLLM GPT-OSS-20B synthetic serving benchmark (1,024 input and 256 output tokens/request). TTFT is in milliseconds; $c$ is configured maximum request concurrency.}
\label{tab:concurrency}
\centering\small
\begin{tabular}{@{}rrrrrr@{}}
\toprule
$c$ & Requests & Req/s & Out tok/s & Med. TTFT & P99 TTFT\\
\midrule
1 & 25 & 1.27 & 324 & 14.18 & 15.25\\
2 & 50 & 2.24 & 573 & 16.51 & 21.29\\
4 & 100 & 3.99 & 1,021 & 26.23 & 30.84\\
8 & 200 & 6.58 & 1,685 & 38.19 & 48.13\\
16 & 400 & 10.35 & 2,650 & 69.54 & 500.68\\
32 & 800 & 16.09 & 4,118 & 95.85 & 905.02\\
64 & 1,600 & 21.31 & 5,456 & 441.24 & 937.65\\
\bottomrule
\end{tabular}
\end{table}

\section{Discussion and Design Implications}
\textbf{Correctness is not availability.} Qwen's high accuracy conditional on an answer contrasts with its lower end-to-end task success. Reasoning-token exhaustion and missing final answers are plausible contributors but require finish-reason and server-log analysis before causal claims. Services should expose coverage and tail latency alongside accuracy.

\textbf{Agentic capability has a resource price.} The evaluated Codex workflow incurs substantially higher runtime and reported token volume than one-shot generation while passing fewer small-function tests. Its input accounting includes cache hits, so token multipliers are not cost or energy multipliers. More realistic multi-file tasks and controlled agent settings are needed before generalizing.

\textbf{Recent documents reveal a different baseline.} The new institutional-document workload reduces the ceiling effect observed on SciQ: baseline Qwen mostly abstains, whereas retrieval enables substantially more document-specific answers. Yet cross-document accuracy remains poor, and RAG latency is higher. The 12 unanswerable cases show promising abstention behavior in both conditions, subject to independent validation.

\textbf{RAG value depends on coverage.} Expected-document retrieval succeeds for 84.8\% of covered questions, and the accuracy benefit is concentrated in that group. Outside-corpus retrieval can add latency without measurable accuracy improvement. Explicit evidence-availability checks, abstention policies, and better retrieval units are promising operational improvements.

\textbf{Controlled visual evidence can simplify uncertainty handling.} Both models solve all tested synthetic chart, table, and linear-workflow questions when shown images and correctly abstain without images when permitted. Counterfactual variants show predictions tracking changed visual content. Perfect scores also indicate that this workload may be too easy to distinguish stronger vision capabilities; more complex diagrams, image degradation, and human-authored visual tasks are needed.\par
\textbf{Concurrency trade-offs.} The local vLLM stress test shows substantial batching-related throughput gains, but TTFT and TPOT worsen as the configured concurrency cap rises. The observed backend throughput does not include authentication, gateway routing, or browser overhead. A production capacity target requires repeated, duration-matched trials and service-level latency objectives.\par
\textbf{Governance and scaling boundaries.} A single four-H100 server establishes feasibility, not concurrency scaling, cost effectiveness, or privacy compliance. Future work should measure queueing under simultaneous users, throughput versus concurrency, GPU memory pressure, model cold starts, token accounting, guardrail effectiveness, access controls, and energy per completed task. Sensitive institutional data should be de-identified or handled under approved governance before use.

\section{Limitations and Future Work}
Our model comparison is confounded by differences in model capacity, quantization or inference settings, serving engine, GPU assignment, and potential shared load. The 300 MMLU questions cover only six subjects; they do not measure instructional effectiveness. HumanEval may underrepresent the value of agents on larger repositories, and only two full Codex correctness runs are available. The repeated seven-task study is exploratory. The SciQ knowledge corpus was constructed from test-set support passages, creating an intentionally favorable evidence-availability condition; questions and answer keys were not included. Expected-document string matches can miss semantically adequate alternative evidence and do not verify citation faithfulness. The recent-document benchmark is small and manually constructed; the semantic grades are provisional ChatGPT judgments rather than independent human annotations. The designation of unanswerable items and source support must be verified by independent reviewers, and document recency does not prove absence from pretraining. The visual dataset is synthetic and template-driven, with conspicuous numeric labels, four-stage linear flows, and simple maximum-value queries. It was generated after model deployment, reducing exact-image memorization risk, but perfect accuracy suggests a ceiling effect. Counterfactual pairs share structure, and a single run does not quantify stochastic robustness. The no-image forced and abstention conditions have different instructions, so their latency differences cannot be attributed solely to visual input. The added vLLM stress test is a single run at each setting, with different request counts and durations; its synthetic fixed-length prompts do not represent real user arrivals or mixed-model workloads. The reported peak-concurrent-requests field exceeds the configured client cap in the logs and is not interpreted as a count of distinct users. No per-request end-to-end latency distribution, GPU utilization, energy measurement, production gateway load test, student-level outcomes, or independent security audit is reported.

\paragraph{Future work.} We plan repeated, warmed-up full-stack and mixed-workload load tests through LiteLLM and Open WebUI, with realistic arrival patterns, GPU telemetry, tail latency, and service-level goodput. Further work will compare commercial APIs under matched workloads, estimate energy and amortized cost per successful task, and report uncertainty using repeated trials and paired tests. We will also audit Codex tool traces and final artifact extraction, evaluate repository-level coding tasks, independently validate the 192 institutional-document responses with blinded human graders, and examine retrieval parameters and answer faithfulness. More challenging visual tasks and approved real-user and governance evaluations will extend the present pilot.

\section{Conclusion}
USC AIHub demonstrates how a university research computing facility can expose heterogeneous open-weight models through shared web and API interfaces and support coding and document-grounded workflows on existing GPUs. Four workload families, including two complementary RAG benchmarks and controlled visual understanding, show why institutional model selection must account for answer coverage, latency, agent overhead, grounding, visual evidence use, and abstention alongside nominal accuracy. The pilot provides an empirical foundation for future capacity planning and application-specific service policies, while an initial local vLLM load test characterizes the trade-off between serving throughput and first-token responsiveness. Full-stack concurrency scaling, governance, and educational impact remain open questions.

\begin{acks}
The authors thank the University of South Carolina research computing community for access to the AIHub pilot infrastructure.
\end{acks}

\section*{Artifact Availability}

The experimental artifacts associated with this study
include benchmark evaluation scripts, dataset selection
manifests, model prompts, retrieval configurations,
synthetic visual dataset generation code, scoring
procedures, and performance measurement logs.
These artifacts are intended to facilitate
reproducibility and future comparative evaluations
of university-hosted generative AI services.
A public artifact repository is currently under
preparation. Institution-specific deployment
configurations, authentication credentials, and
sensitive operational information will be excluded
from the public release to comply with university
security and data-governance requirements.

\section*{Ethics and Privacy Statement}

This study evaluates AI infrastructure using public benchmarks, publicly available institutional documents, and synthetic visual data. No student records, private research datasets, or identifiable user interaction logs are analyzed. Although university-hosted AI services provide greater institutional control over data and access, local deployment alone does not guarantee privacy, security, fairness, or regulatory compliance. Future evaluations involving real users or sensitive institutional data will be conducted subject to applicable institutional review and data-governance requirements.

\bibliographystyle{ACM-Reference-Format}
\bibliography{AIHub}

\end{document}